\documentclass[runningheads]{llncs}
\usepackage[T1]{fontenc}
\usepackage{newtxtext}       %
\usepackage[varvw]{newtxmath}       
\usepackage{algorithm}
\usepackage{booktabs}
\usepackage{amsmath}
\usepackage{todonotes}

\DeclareMathOperator*{\argmax}{arg\,max}
\newcommand{\best}[1]{\textbf{#1}}
\newcommand{\second}[1]{\underline{#1}}
\newcommand{\ci}[1]{\,{\scriptsize$\pm$#1}}

\usepackage{hyperref}
\usepackage{graphicx}
\begin{document}
\title{Quantifying Modality Contribution in Continuous User Memory}
%
%
%


\author{Yurii Laba\inst{1,2} \and
Kyrylo Yemets\inst{1,3} \and
Viktor Zozulia\inst{1} \and
Yana Kurliak\inst{1} \and
Mariya Hirna\inst{1}}
\authorrunning{Y. Laba et al.}
%
\institute{MacPaw AI\&Research, Kyiv, Ukraine\\
\email{\{yurii.laba,ruiite,vwicky,kurlyana,maryhirna\}@macpaw.com} \and
The Machine Learning Lab, Ukrainian Catholic University, Lviv, Ukraine \and
Department of Artificial Intelligence, Lviv Polytechnic National University, Lviv, Ukraine}

\maketitle              
\begin{abstract}


Personalized desktop agents must transform continuous, multimodal traces of user activity into a memory that contains enough useful information for retrieval while remaining compact over time. However, it remains unclear which observation modalities capture the most useful user knowledge, how complementary those modalities are, and how repeated observations should be consolidated without losing meaningful updates or recurring behavior. Our work quantifies how different modalities contribute to persistent memory representations and proposes methods for consolidating complementary modality-specific information into a compact and compute-efficient combination of modalities. We evaluate four desktop modalities: screen pixels, OCR text, accessibility trees, and interaction metadata, individually and in combinations. We additionally compare four proposition-merging strategies that reduce redundancy, incorporate temporal information, and control memory growth. Because repeated observations may restate existing knowledge, reflect updates, or capture recurring patterns, effective consolidation must distinguish redundant from novel, updated, and cyclic information. Our results show that Screen and OCR are the most accurate and stable individual modalities, with further gains from all pairwise combinations. At the same time, accessibility trees combined with interaction metadata offer the best overall trade-off between performance and computational efficiency. These findings highlight the complementary roles of modality selection and memory consolidation: modalities determine what user knowledge is captured, while consolidation determines what persists over time. Quantifying modality contribution together with proposition consolidation provides a principled basis for building compact, informative user representations for personalized and agentic information retrieval systems.



\end{abstract}
\section{Introduction}
Desktop agents increasingly operate across applications and support tasks that extend beyond a single interaction \cite{nguyen-etal-2025-gui,shaikh2025creatinggeneralusermodels}. Effective long-term assistance therefore requires persistent representations of user-related information, including activities, preferences, skills, goals, and recurring behavioral patterns. External memory and user-modeling mechanisms provide a way to accumulate such information over time and make it available in future interactions \cite{hu2026memoryageaiagents,Purificato2024UserMA,shaikh2025creating}.

Constructing these representations from desktop activity is challenging because the same activity can be observed through multiple modalities. Different signals may provide complementary evidence \cite{qiang-etal-2025-exploring}, but may also encode overlapping information at different levels of detail and computational cost. This creates two related design questions: which modalities are worth processing, and how should information derived from multiple modalities be combined? User-related information inferred independently from different modalities may overlap, reinforce one another, differ in specificity, or occasionally conflict, making the merging strategy itself an important design choice.

Prior multimodal user-modeling work demonstrates the value of heterogeneous signals \cite{qiang-etal-2025-exploring,nie2026personavlm}, while recent work shows that the contribution of individual modalities can depend on the mechanism used to combine them \cite{ye2026multimodal}. A similar representation choice arises in computer-use agents, which reason over screenshots, OCR-derived text, or structured interface information such as accessibility trees \cite{nguyen-etal-2025-gui,lin2025showui,chen-etal-2025-guicourse}. Existing work in this area largely evaluates such representations through task completion, grounding, or interaction performance, whereas their contribution to persistent semantic representations of the user has received less direct study. It therefore remains unclear which desktop modalities offer the best quality--cost trade-off and how their semantic outputs should be consolidated.

We study these questions using natural-language propositions as a common representation of user-related information inferred from desktop activity, following the observation-to-proposition abstraction of GUM~\cite{shaikh2025creating}. We consider four observation modalities: Screen, OCR, accessibility tree information (AX), and interaction metadata. Representing each modality through the same semantic abstraction allows us to compare heterogeneous inputs independently of their original format and to evaluate alternative strategies for merging their outputs.

Specifically, we address the following research questions:

\begin{enumerate}
    \item \textbf{RQ1:} How does each modality contribute to propositions quality and computational efficiency relative to the other modalities?

    \item \textbf{RQ2:} What is the most effective way to merge propositions generated from different modalities?

    \item \textbf{RQ3:} Which combination of modalities and merging mechanisms provides the best quality--efficiency trade-off?

    \item \textbf{RQ4:}   Can small on-device language models turn passively captured majority of user activities of what frontier model? 
    
\end{enumerate}

By answering these questions, we provide a systematic basis for designing multimodal user-memory systems. Rather than assuming that additional modalities necessarily improve the resulting representation, we quantify when they contribute complementary information, when they introduce redundancy, and how their outputs can be consolidated efficiently.

\section{Background and Related Work}

\label{sec:related-work}
\textbf{Multimodal User Modeling and Modality Contribution.} User modeling has long exploited implicit behavioral traces to infer information that users do not explicitly provide. Early personal information retrieval systems used heterogeneous evidence: \emph{Stuff I've Seen} indexed previously encountered emails, web pages, documents, and appointments~\cite{10.1145/860435.860451}, while Teevan et al.~\cite{10.1145/1076034.1076111} constructed user-interest models from queries, visited web pages, documents, and email to personalize search results.

Recent work extends this idea to multimodal user representations. Qiang et al.~\cite{qiang-etal-2025-exploring} construct user profiles from historical review text and images, exploiting their complementary information, while long-term multimodal personalization systems maintain user-specific information from multimodal interaction histories~\cite{nie2026personavlm}. However, the contribution of individual modalities is not always isolated. In multimodal recommendation, Ye et al.~\cite{ye2026multimodal} show that the utility of textual and visual information varies substantially and that multimodal gains depend on the fusion mechanism.

A similar trade-off arises when observing computer activity. GUI systems can reason from screenshots or textual and structured representations such as OCR and accessibility metadata~\cite{lin2025showui,chen-etal-2025-guicourse,11093438}, which differ in computational cost and redundancy. ShowUI reduces redundant visual tokens to improve efficiency~\cite{lin2025showui}, while A11y-Compressor reduces redundancy in accessibility-tree observations while improving downstream performance~\cite{11093438}. We therefore treat observation modality as an explicit experimental variable and compare modalities under a common semantic representation in terms of proposition quality and processing efficiency.

\textbf{Semantic Memory and Information Consolidation.} Long-running personalized systems must determine how information should be maintained as evidence accumulates. Memory architectures therefore separate storage, retrieval, and abstraction. Generative Agents~\cite{10.1145/3586183.3606763}, for example, store experiences, retrieve relevant records, and synthesize higher-level reflections, while Reflective Memory Management summarizes interactions at multiple granularities to avoid fragmented representations~\cite{tan-etal-2025-prospect}.

Several approaches are particularly relevant to proposition-level representations. FraCom~\cite{ke-etal-2025-flexibly} represents conversational history as propositional units and composes them through shared semantic arguments. RecMem~\cite{dai-etal-2026-recmem} reduces consolidation cost by invoking expensive memory extraction only after semantically related interactions recur. SAGE classifies candidate facts as novel, redundant, or uncertain using embeddings and invokes an LLM only when previous information needs updating~\cite{wang2026sagenoveltygateefficient}. Together, these works show that consolidation affects both memory utility and processing cost.

The approaches above primarily consolidate information accumulated temporally within conversation or interaction histories. Although SAGE accounts for the evolving contents and density of the memory store, it does not explicitly model the temporal distance between semantically similar observations. Our setting introduces a complementary problem: multiple modalities observe the same underlying computer activity and independently produce proposition sets that may contain overlapping or complementary information. We therefore study cross-modal proposition merging as an explicit experimental variable rather than treating consolidation as a fixed component of the memory architecture.

\textbf{General User Models from Computer Activity.} The closest work to our setting is GUM~\cite{shaikh2025creating}, which constructs an application-independent representation of a user from unstructured computer-use observations, including screenshots, and represents inferred context as confidence-weighted natural-language propositions. New propositions are matched with related existing propositions and revised as additional evidence becomes available.

\begin{figure}[t]
    \centering
    \includegraphics[width=\linewidth]{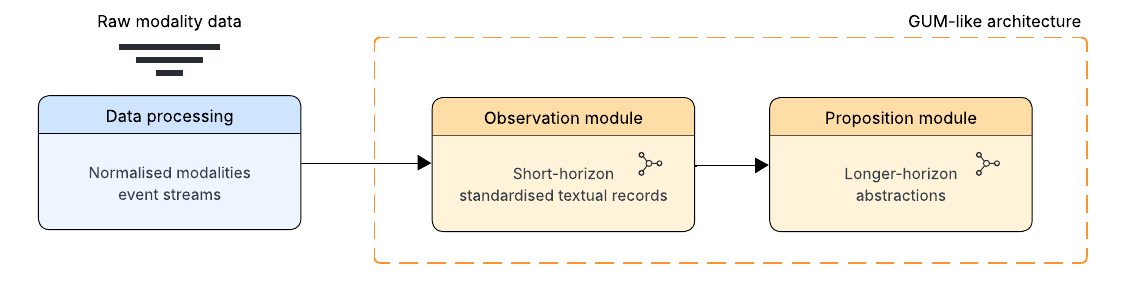}
    \caption{Observation-to-proposition abstraction adopted from GUM}
    \label{fig:gum_pipeline}
\end{figure}

Figure~\ref{fig:gum_pipeline} illustrates the observation-to-proposition abstraction adopted in our work: modality-specific signals are transformed into short-horizon observations and subsequently into semantic propositions. We keep this abstraction fixed throughout our experiments.

Although GUM provides an extensible observation abstraction, its evaluation does not systematically compare computer-use modalities or cross-modal proposition-merging strategies. We study these dimensions by varying the available modality subset and merging mechanism and evaluating their effects on proposition quality and computational efficiency.

\section{Data}
\textbf{Data Collection} We use 13 desktop-activity recording sessions collected on macOS with a custom tool, totaling 36.2 hours of activity. Individual sessions range from 54 to 350 minutes.

Each recording contains continuous screen video at 24\,fps and event streams describing application activity, accessibility information, mouse interaction, and keyboard input. The sessions span web browsing, software development, document editing, communication, and other multi-application workflows. Several users contributed recordings on multiple days, providing both within- and cross-session variation.

\begin{figure}[t]
    \centering
    \includegraphics[width=\linewidth]{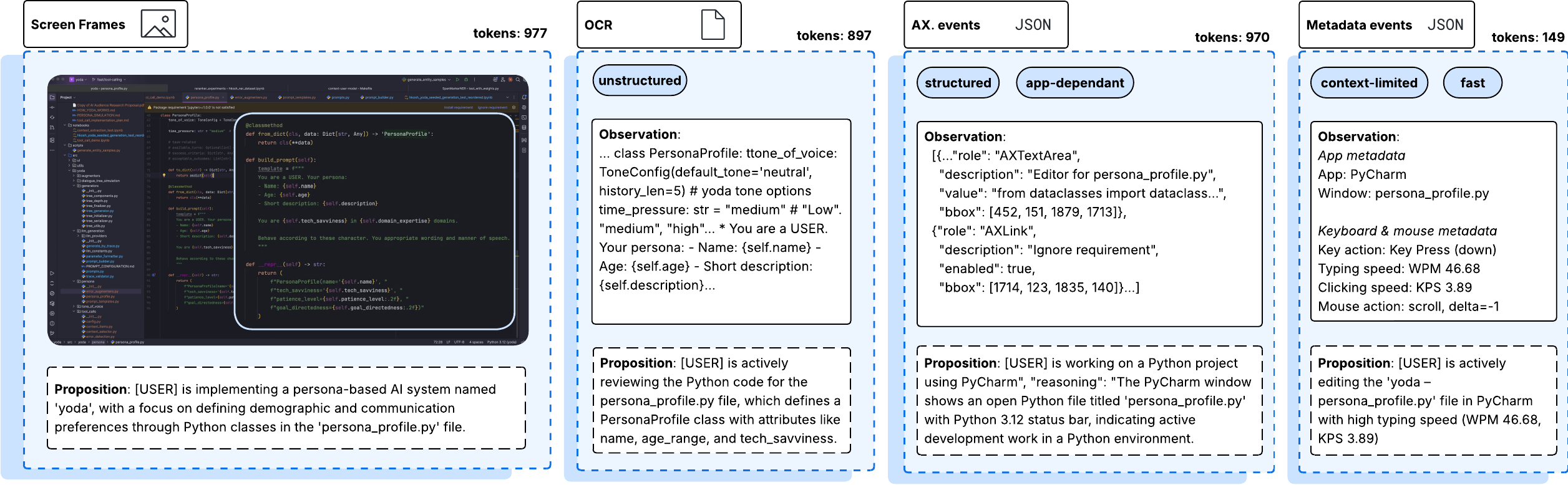}
    \caption{Overview of the four input modalities used in our experiments:
    \textsc{Screen}, \textsc{OCR}, \textsc{AX}, and \textsc{Metadata}.}
    \label{fig:modalities}
\end{figure}

\textbf{Modalities and Event Construction} We derive four representations of the recorded activity: \textsc{Screen}, \textsc{OCR}, accessibility information (\textsc{AX}), and interaction \textsc{Metadata}. Figure~\ref{fig:modalities} illustrates the information exposed by each representation.

\textbf{Screen.} The \textsc{Screen} modality is derived from the recorded video using content-based frame selection. A frame is retained when more than 0.5\% of pixels differ from the previously saved frame and the new visual state remains stable for at least one second. Consecutive retained frames are paired to form the inputs used by the downstream pipeline. This modality is the most expensive to acquire and process: it requires continuous screen capture, storage of the retained frames, and a vision-language model to describe each frame pair.

\textbf{OCR.} The \textsc{OCR} modality uses the same retained frames and therefore shares the same event boundaries as \textsc{Screen}. OCR extracts only the visible text from each image, discarding most visual and layout information. The extracted output is represented as plain text before subsequent processing. Although OCR avoids the vision-language model, it still depends on screen capture and adds a per-frame OCR pass, so its acquisition cost remains substantially higher than that of the event-driven modalities.

\textbf{Accessibility tree information.} The \textsc{AX} modality is derived from event-triggered accessibility-tree snapshots associated with application and window changes. Native applications expose macOS accessibility information, while browser content may use a browser accessibility representation. Raw trees are simplified by removing geometry and internal identifiers, filtering hidden elements, and retaining semantic information such as element roles, labels, values, URLs, and state. The resulting hierarchy is serialized as indented text. Accessibility coverage is application-dependent: some events contain little or no usable accessibility information, while complex browser pages can produce very large trees.

\textbf{Interaction metadata.} The \textsc{Metadata} modality summarizes intervals between consecutive application events. Each record contains the foreground application, window information, and interval duration, and may additionally include aggregated mouse activity, typing statistics, and reconstructed keyboard text. Compared with the other textual representations, metadata is compact and captures interaction context rather than the rendered interface itself. Both \textsc{AX} and \textsc{Metadata} are obtained from system events at negligible cost, without screen capture or any model inference at collection time.

The modalities are not aligned one-to-one: \textsc{Screen} and \textsc{OCR}
share frame boundaries, whereas \textsc{AX} and \textsc{Metadata} follow
application and window events at different rates. Because the event-driven
modalities are nearly free to collect while the frame-based ones are costly,
we ask whether the cheap modalities can substitute for, or usefully
complement, the expensive ones.


\begin{figure}[t]
  \centering
  \begin{minipage}[t]{0.46\textwidth}
    \centering
    \includegraphics[width=\linewidth]{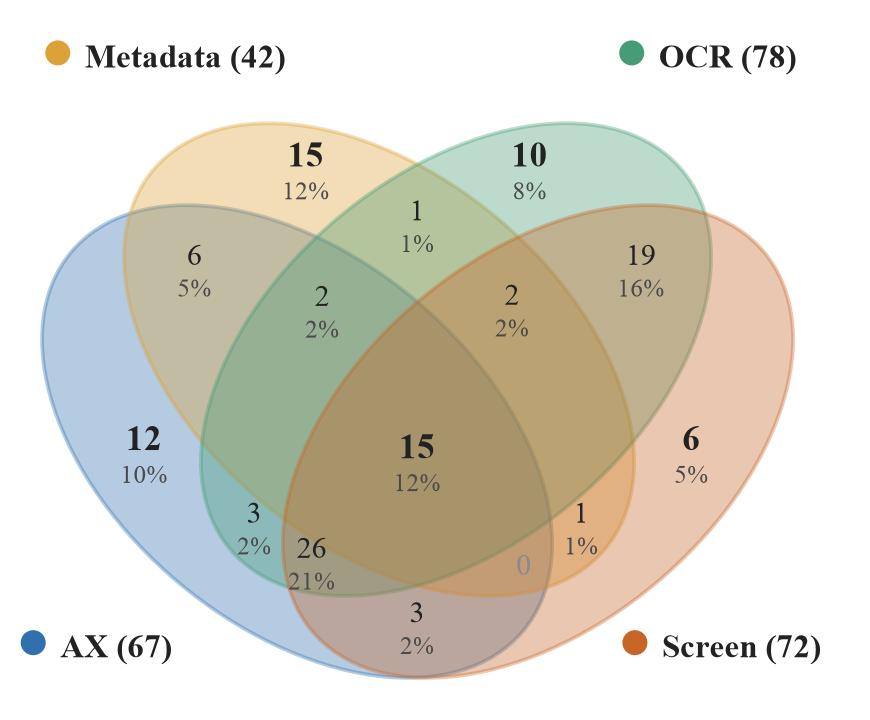}\\[3pt]
    {\small (a) How the four topic sets overlap}
  \end{minipage}\hfill
  \begin{minipage}[t]{0.52\textwidth}
    \centering
    \includegraphics[width=\linewidth]{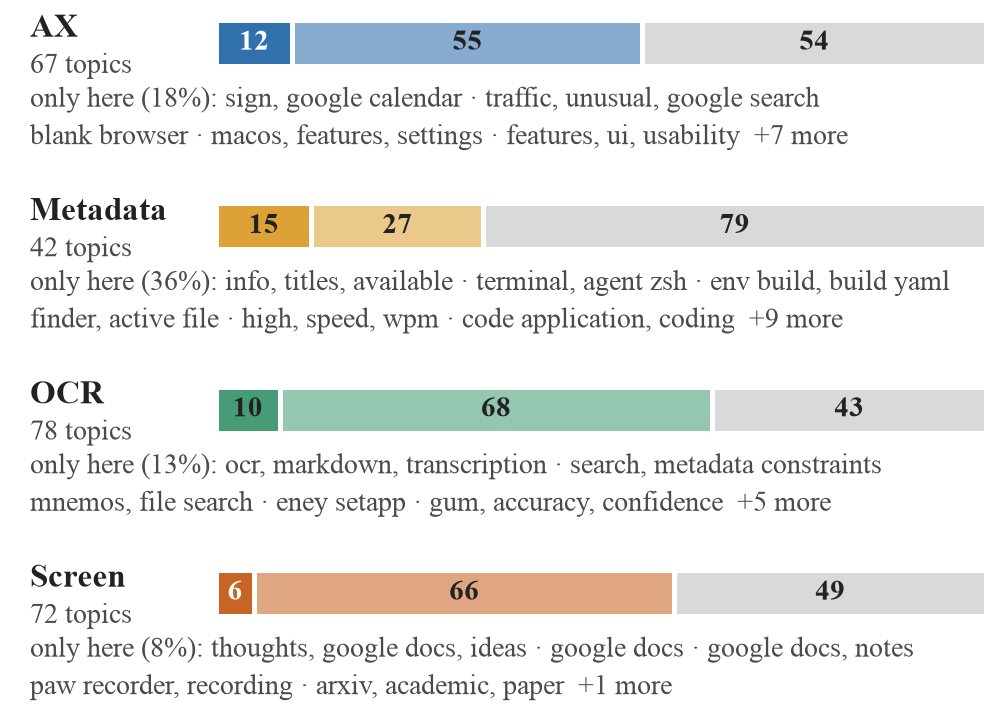}\\[3pt]
    {\small (b) Each modality against the other three}
  \end{minipage}
  \caption{The topic sets of the four modalities (Sec.~3). In (a), each region gives
  the number of topics and its share of the 121 topics in any set. In (b), every bar
  is those 121 topics, split into topics only this modality has, topics shared with at
  least one other, and topics only the other three have; below each bar, examples of
  the topics only that modality contains, named by their c-TF-IDF keywords.}
  \label{fig:topic-overlap}
\end{figure}

\textbf{Modalities share a core and differ at the margins.}
We cluster the 117k propositions that six extraction models produced on eleven sessions with BERTopic (\texttt{paraphrase-\allowbreak multilingual-\allowbreak MiniLM-L12-v2} embeddings, UMAP to five dimensions, HDBSCAN with a minimum topic size of 100, c-TF-IDF labels), which yields 138 topics.\footnote{GPT-5.5, Gemma-4-E4B, Qwen3-VL-4B/8B, LFM2.5-VL-1.6B and LFM2.5-8B-A1B, the last on the text modalities only. Names and identifiers are masked before embedding; the 32\% of propositions HDBSCAN leaves as outliers are not assigned to a topic.} A modality's \emph{topic set} is every topic holding at least 0.3\% of its clustered propositions; 121 topics are in at least one set, and Figure~\ref{fig:topic-overlap} shows how the four sets overlap and what each modality has alone. Fifteen topics are in all four sets and hold 41\% of the clustered propositions: the applications in daily use (Zoom, Slack, Chrome, GitHub, Figma, Spotify, Xcode) and the users' main projects. Beyond that core the sets split by acquisition cost. OCR and \textsc{Screen} are near-twins (Jaccard 0.70), AX sits with them (0.46), and \textsc{Metadata} is the most distinct set (0.19--0.27). \textsc{Metadata} also has the largest share of topics of its own (36\%), but they describe \emph{how} the user worked (shell sessions, typing speed, window titles), and it misses 75\% of what the other three cover: a complement to a visual modality, not a substitute. AX's own topics are the browser states a screenshot passes over, such as sign-in pages and blank tabs; \textsc{Screen} has almost none of its own (8\%).

\begin{figure}[t]
    \centering
    \includegraphics[width=0.8\linewidth]{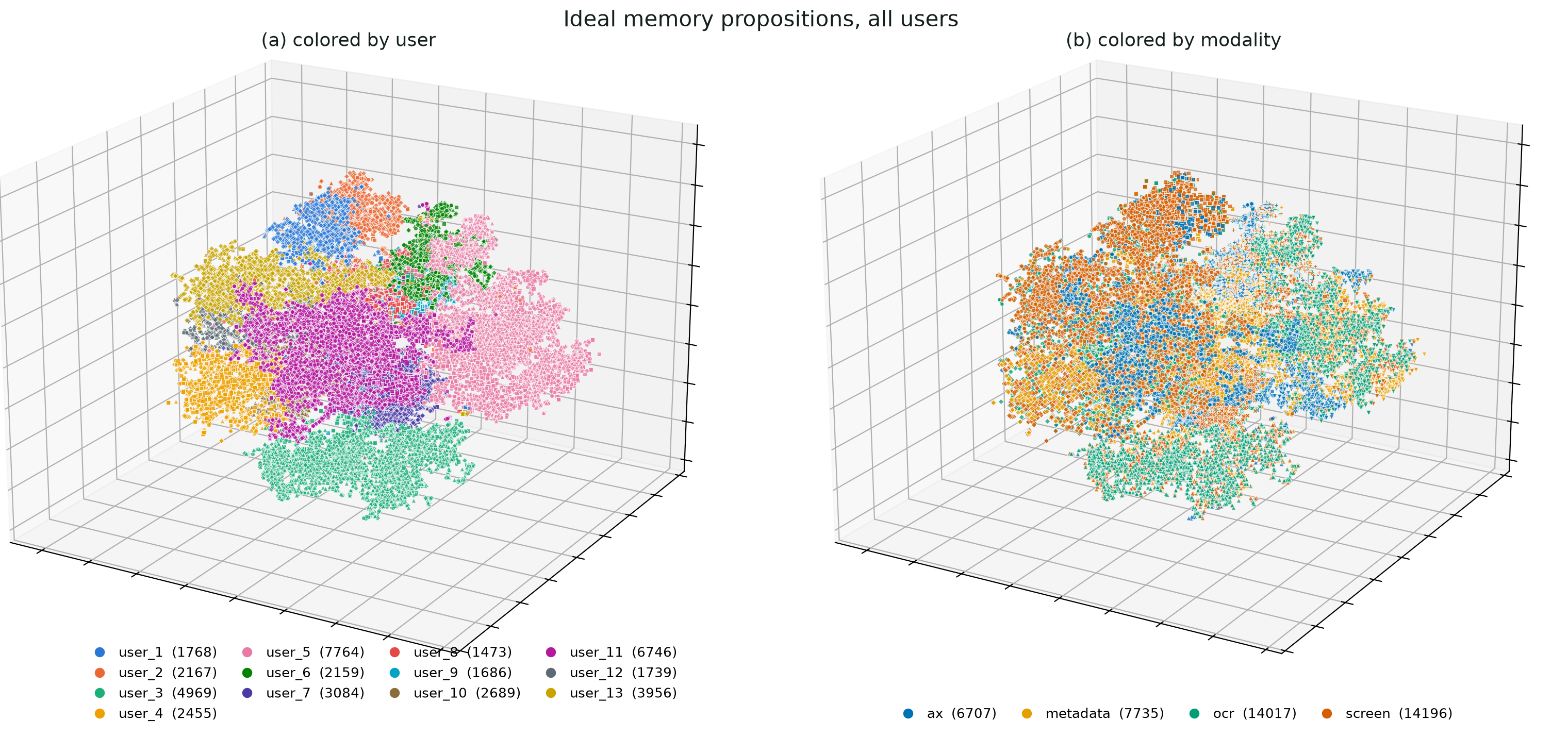}
    \caption{3D t-SNE of sentence embeddings of all 42.7k GPT-5.5 reference propositions (13 users), colored (a) by user and (b) by modality. Users form distinct clusters; modalities interleave within each user.}
    \label{fig:embeddings_tsne}
\end{figure}

\textbf{Users are diverse, modalities not as much.}\label{sec:data:modalities} Figure~\ref{fig:embeddings_tsne} embeds all GPT-5.5 reference propositions with a sentence encoder and projects them with t-SNE. Propositions cluster tightly by user, while the four modalities are largely intermixed within each user's cluster.\footnote{In the original 384-d embedding space, a proposition's 10 nearest neighbours share its user 97.3\% of the time, but share its modality only 56.8\% of the time. Within a user, the mean cosine distance between modality centroids is 0.08--0.13, versus 0.58 between centroids of different users.} Modality centroids are thus roughly 5--8$\times$ closer to each other than users are. \textsc{Screen} and \textsc{OCR} are nearly indistinguishable (centroid distance 0.007), consistent with their shared frame boundaries, while \textsc{Metadata} is the most distinct source (0.11--0.13 from the others).

\section{Methodology}
We adopt the observation-to-proposition pipeline described in Section~\ref{sec:related-work} and keep proposition generation fixed across experimental conditions. Each modality produces a time-ordered sequence of propositions, where \(p_i=(x_i,t_i)\) contains proposition text \(x_i\) and the batch index \(t_i\) from which it was inferred.

Because repeated observations across time and modalities can produce redundant information, we evaluate merging at two levels. At the proposition level, propositions from the selected modalities are combined and processed using one of three methods: \emph{Dedup}, \emph{Synthesis}, or \emph{Temporal}. \emph{Dedup} retains one representative proposition from each redundancy group, while \emph{Synthesis} generates a consolidated proposition for each group. \emph{Temporal} instead performs online filtering while accounting for the time axis, since semantically similar propositions may describe repeated, updated, or recurring information and should therefore not always be treated as redundant.

At the observation level, modality-specific observations are merged before proposition extraction. This can reduce the number of propositions that need to be generated and, in some settings, avoid transcription altogether. We evaluate two variants: \emph{Obs-Summary} and \emph{Obs-Transcript}. Both identify redundant observations using their summaries; \emph{Obs-Summary} generates propositions from the merged summary alone, whereas \emph{Obs-Transcript} additionally provides the corresponding transcription. 

\textbf{Input composition for Screen.} Screen is the only modality whose observations are themselves model-generated. Following the GUM pipeline, each frame pair is transcribed and summarized using VLM, and the propositions are then extracted from the resulting text. We ask whether this step is necessary and perform ablation of input composition. Results are reported in Section~\ref{sec:resutls:visual}.

\label{sec:method:merging}

\textbf{Merging Methods: Shared redundancy detection.}
\emph{Dedup} and \emph{Synthesis} use the same two-stage procedure. Each proposition \(x_i\) is mapped to an \(\ell_2\)-normalized embedding \(e_i\)\footnote{All semantic embeddings used by the merging methods, including observation-summary embeddings, are computed with \texttt{all-MiniLM-L6-v2}.}. Pairs whose cosine similarity exceeds \(\tau_{\mathrm{emb}}\) are then scored by a cross-encoder \(R\). We consider \(p_i\) and \(p_j\) redundant when
\begin{equation}
    \langle e_i,e_j\rangle \geq \tau_{\mathrm{emb}}
    \quad\land\quad
    \sigma\!\left(R(x_i,x_j)\right) \geq \tau_{\mathrm{rr}}.
    \label{eq:redundancy}
\end{equation}
Redundant pairs form edges in an undirected graph, whose connected components define redundancy clusters \(\mathcal{K}=\{K_1,\ldots,K_r\}\).

\textbf{Merging Methods: Dedup.}
For each redundancy cluster \(K\), \emph{Dedup} retains its embedding medoid
\begin{equation}
    i^*
    =
    \argmax_{i\in K}
    \sum_{j\in K}\langle e_i,e_j\rangle,
    \label{eq:medoid}
\end{equation}
while singleton clusters remain unchanged. The method is fully extractive: one observed proposition represents each cluster and no new text is generated.

\textbf{Merging Methods: Synthesis.}
\emph{Synthesis} operates on the same clusters but replaces each non-singleton cluster with a single LLM-generated proposition that consolidates the information supported by its members. Singleton clusters remain unchanged, and failed generations fall back to the medoid in Eq.~\ref{eq:medoid}. Because \emph{Dedup} and \emph{Synthesis} use identical clusters, their comparison isolates extractive versus generative consolidation.

\textbf{Merging Methods: Temporal.}
\emph{Temporal} processes propositions chronologically and compares each candidate \(p_i\) with previously accepted anchors \(A\). To distinguish nearby redundancy from information that recurs later, semantic similarity is discounted by batch distance:
\begin{equation}
    s_{\lambda}(i,a)
    =
    \langle e_i,e_a\rangle
    \exp\!\left(-\frac{|t_i-t_a|}{\lambda}\right),
    \label{eq:temporal-decay}
\end{equation}
where \(\lambda\) controls temporal decay. Proposition \(p_i\) is discarded when
\begin{equation}
    \max_{a\in A}s_{\lambda}(i,a) \geq \tau_{\mathrm{nov}},
\end{equation}
and otherwise becomes a new anchor. Thus, nearby repetitions are more likely to be removed, while semantically similar information can be retained when it recurs later. Only accepted anchors participate in subsequent comparisons.

\textbf{Merging Methods: Observation-level merging.}
\emph{Obs-Summary} and \emph{Obs-Transcript} instead remove redundancy before proposition generation. Observations from the selected modalities are pooled chronologically and divided into non-overlapping \(w\)-second windows. Within each window, observations whose summary similarity exceeds \(\tau_{\mathrm{obs}}\) are grouped and represented by their medoid. These representatives are then processed chronologically against a persistent store and retained only when they are not redundant with an existing entry.

Both variants retain exactly the same observations and differ only in the information passed to the proposition generator. \emph{Obs-Summary} provides the retained summary alone, whereas \emph{Obs-Transcript} additionally provides its corresponding transcription. Their comparison therefore isolates the contribution of transcription detail while keeping observation selection fixed.

\begin{table}[t]
\centering
\small
\caption{Merging methods. \emph{No Merge} serves as the baseline.}
\label{tab:merging-methods}
\begin{tabular}{@{}llll@{}}
\toprule
\textbf{Method}
& \textbf{Level}
& \textbf{Redundancy detection}
& \textbf{Representation} \\
\midrule
No Merge
& proposition & -- & all propositions \\
Dedup
& proposition & embedding + cross-encoder & medoid proposition \\
Synthesis
& proposition & embedding + cross-encoder & synthesized proposition \\
Temporal
& proposition & time-decayed embedding & accepted proposition \\
Obs-Summary
& observation & summary embedding & retained summary \\
Obs-Transcript
& observation & summary embedding & summary + transcription \\
\bottomrule
\end{tabular}
\end{table}

\section{Experimental Setup}
\textbf{Evaluation Protocol.}\label{sec:eval}
We vary the extraction model $e$, the modality subset $M$, and the merging
strategy $g$. Each candidate memory is
$\widehat{P}_{e,M,g} = g\big(\operatorname{concat}_{m\in M} P_{e,m}\big)$,
where $P_{e,m}$ are the propositions extracted by $e$ from modality $m$.
We evaluate all 11 subsets: four single modalities, six pairs, and the full set.
Each subset is run with every applicable model and strategy. Text-only models
are excluded from subsets containing \textsc{screen}.

\textbf{Reference and baselines.} No exhaustive human annotation exists, so for
each session we build a reference set $G_s$ by running the same extraction
procedure with \texttt{gpt-5.5} on all four modalities and collapsing
cross-modality duplicates.\footnote{$G_s$ is therefore a high-coverage,
model-based target rather than absolute ground truth. Sharing the proposition
representation keeps the extraction framework fixed while we vary modalities
and merging.} The merging baseline is \emph{No Merge}, which keeps the
concatenated propositions unchanged. The single-modality configurations serve
as modality baselines.


\textbf{Metrics: Soft coverage.} Threshold-based matching treats near-matches like
unrelated pairs and lets paraphrases inflate counts. We instead compare the
\emph{regions of meaning} that two sets cover in the embedding space of
Sec.~\ref{sec:method:merging}. A proposition $p$ covers a point $x$ with weight
$\mu_p(x)$ rising linearly from $0$ at $\cos(x,p)\le\ell$ to $1$ at
$\cos(x,p)\ge h$, and a set $S$ covers $x$ as strongly as its closest member,
$\mu_S(x)=\max_{p\in S}\mu_p(x)$. We measure the covered volume at probe points
$q \in G_s \cup \widehat{P}$, weighting each probe by the inverse of the number
of propositions covering it, $w_q = 1/\sum_{p}\mu_p(q)$, so a cluster of
paraphrases counts as one fact:
\begin{equation}
    \mathrm{P}_{\text{soft}} =
    \frac{\sum_q w_q \min\big(\mu_{\widehat{P}}(q),\mu_{G_s}(q)\big)}
         {\sum_q w_q\, \mu_{\widehat{P}}(q)},
    \qquad
    \mathrm{R}_{\text{soft}} =
    \frac{\sum_q w_q \min\big(\mu_{\widehat{P}}(q),\mu_{G_s}(q)\big)}
         {\sum_q w_q\, \mu_{G_s}(q)}.
\end{equation}
$\mathrm{P}_{\text{soft}}$ is the share of the candidate's region supported by
the reference, which penalises unsupported content. $\mathrm{R}_{\text{soft}}$
is the share of the reference's region the candidate recovers. We report their
harmonic mean $F_{1,\text{soft}}$.

\textbf{Metrics: Threshold calibration.} Propositions about one user share a topic, so
even unrelated pairs can reach high cosine, while true paraphrases sometimes do
not. We therefore calibrate $\ell$ and $h$ against the cross-encoder
\texttt{ms-marco-MiniLM-L-6-v2}. We sample proposition pairs across the cosine
range and estimate the probability that the cross-encoder judges a pair to state
the same fact. We place $\ell$ where a match becomes more likely than not and
above the cosine typical of unrelated propositions about the same user, and $h$
where matches are near-certain. The metric thus follows the cross-encoder's
notion of fact identity but needs only embeddings at evaluation time.

\textbf{Metrics: Efficiency.} We measure computational cost as LLM calls per session,
summed over the included modalities, and compactness as the number of
propositions in the final memory. Both are read jointly with
$F_{1,\text{soft}}$: a configuration is better when it keeps more distinct,
supported information at lower cost or smaller size.

\textbf{Implementation Details.} \label{sec:implementation}
We evaluate 12 open-weight models from 1.6B to 9B parameters: Qwen3.5 (4B, 9B), Qwen3 (4B, 8B), Qwen3-VL-Instruct (4B, 8B), Gemma-4-E4B-it, LFM2.5-VL (1.6B), LFM2.5-8B-A1B, Granite-4.1 (3B, 8B), and NVIDIA-Nemotron-3-Nano-4B. The three vision-capable families (Qwen3-VL, Gemma-4, LFM2.5-VL) are also evaluated on \textsc{screen}. All models share prompts and decoding settings.\footnote{Temperature $0.1$, top-$p=1.0$; at most 12k generated tokens for proposition extraction and 5k for intermediate transcription and summarization.} Modality-specific propositions are generated once and cached, so every merging strategy receives identical inputs.\footnote{Experiments ran data-parallel on three NVIDIA RTX 4090 GPUs (CUDA~13.0).} Merging hyperparameters are fixed globally and not tuned per session, modality, or model.\footnote{We use $\tau_{\mathrm{emb}}=0.75$ in all experiments.} Code repository: \href{https://anonymous.4open.science/r/user-understanding-engine-6C62/}{link}.

\section{Results}


\begin{table*}[t]
\centering
\providecommand{\best}[1]{\textbf{#1}}
\providecommand{\second}[1]{\underline{#1}}
\providecommand{\ci}[1]{{\scriptsize$\,\pm\,$#1}}
\providecommand{\yes}{\ensuremath{\checkmark}}
\caption{Soft $\mathrm{F}_1$ of the inferred profile against the reference, by input modalities (rows) and merging method (columns, Sec.~\ref{sec:method:merging}). Each cell is the mean over extraction models, each first averaged over its sessions, $\pm$ the 95\% CI over models; $n$ is the number of models (12 models, 13 sessions in total). Rows with Screen cover the four vision-capable models; the AX+Meta+OCR row covers the eight text-only models, for which it is the full set of available modalities. AX: accessibility tree; Meta: app, mouse and keyboard events; OCR: text recognised in the recording; Screen: recording frames. Best subset per column in \best{bold}, second-best \second{underlined}.}
\label{tab:merging_soft_f1_split}
\small
\setlength{\tabcolsep}{4pt}
\resizebox{\linewidth}{!}{%
\begin{tabular}{@{}ccccrcccccc@{}}
\toprule
\multicolumn{4}{c}{\textbf{Input modalities}} &  &  & \multicolumn{3}{c}{\textbf{Proposition level}} & \multicolumn{2}{c}{\textbf{Observation level}} \\
\cmidrule(r){1-4} \cmidrule(lr){7-9} \cmidrule(lr){10-11}
AX & Meta & OCR & Screen & $n$ & No Merge & Dedup & Synthesis & Temporal & Obs-Summary & Obs-Transcript \\
\midrule
\yes &  &  &  & 12 & 0.303\ci{0.030} & 0.199\ci{0.025} & 0.191\ci{0.024} & 0.294\ci{0.029} & 0.210\ci{0.025} & 0.206\ci{0.026} \\
 & \yes &  &  & 12 & 0.299\ci{0.025} & 0.162\ci{0.022} & 0.155\ci{0.022} & 0.290\ci{0.024} & 0.087\ci{0.013} & 0.088\ci{0.013} \\
 &  & \yes &  & 12 & 0.428\ci{0.043} & 0.305\ci{0.037} & 0.299\ci{0.038} & 0.420\ci{0.042} & 0.291\ci{0.040} & 0.290\ci{0.039} \\
 &  &  & \yes & 4 & 0.424\ci{0.106} & 0.281\ci{0.100} & 0.273\ci{0.095} & 0.416\ci{0.109} & 0.302\ci{0.088} & 0.279\ci{0.071} \\
\addlinespace
\yes & \yes &  &  & 12 & 0.402\ci{0.036} & 0.239\ci{0.032} & 0.230\ci{0.033} & 0.393\ci{0.035} & 0.234\ci{0.026} & 0.232\ci{0.028} \\
\yes &  & \yes &  & 12 & 0.486\ci{0.052} & 0.336\ci{0.043} & 0.330\ci{0.043} & 0.479\ci{0.051} & 0.354\ci{0.041} & 0.353\ci{0.044} \\
\yes &  &  & \yes & 4 & 0.478\ci{0.140} & 0.309\ci{0.125} & 0.302\ci{0.121} & 0.470\ci{0.143} & 0.357\ci{0.098} & 0.328\ci{0.096} \\
 & \yes & \yes &  & 12 & 0.493\ci{0.051} & 0.325\ci{0.042} & 0.318\ci{0.042} & 0.485\ci{0.050} & 0.306\ci{0.040} & 0.305\ci{0.040} \\
 & \yes &  & \yes & 4 & 0.492\ci{0.121} & 0.301\ci{0.109} & 0.293\ci{0.108} & 0.484\ci{0.122} & 0.315\ci{0.085} & 0.288\ci{0.077} \\
 &  & \yes & \yes & 4 & 0.483\ci{0.159} & 0.314\ci{0.140} & 0.307\ci{0.137} & 0.475\ci{0.160} & 0.341\ci{0.121} & 0.315\ci{0.105} \\
\addlinespace
\yes & \yes & \yes &  & 8 & \second{0.525}\ci{0.073} & \best{0.347}\ci{0.054} & \best{0.340}\ci{0.055} & \second{0.518}\ci{0.071} & \second{0.375}\ci{0.037} & \best{0.380}\ci{0.036} \\
\addlinespace
\yes & \yes & \yes & \yes & 4 & \best{0.543}\ci{0.198} & \second{0.341}\ci{0.158} & \second{0.335}\ci{0.155} & \best{0.537}\ci{0.198} & \best{0.390}\ci{0.135} & \second{0.362}\ci{0.137} \\
\midrule
\multicolumn{5}{@{}l}{Mean Soft $\mathrm{F}_1$} & 0.446 & 0.288 & 0.281 & 0.438 & 0.297 & 0.285 \\
\multicolumn{5}{@{}l}{vs.\ No Merge} & --- & $-35$\% & $-37$\% & $-2$\% & $-33$\% & $-36$\% \\
\multicolumn{5}{@{}l}{Propositions per profile} & 772 & 167 & 167 & 607 & 145 & 136 \\
\bottomrule
\end{tabular}
}
\end{table*}

\begin{figure*}[t]
    \centering
    \includegraphics[width=\linewidth]{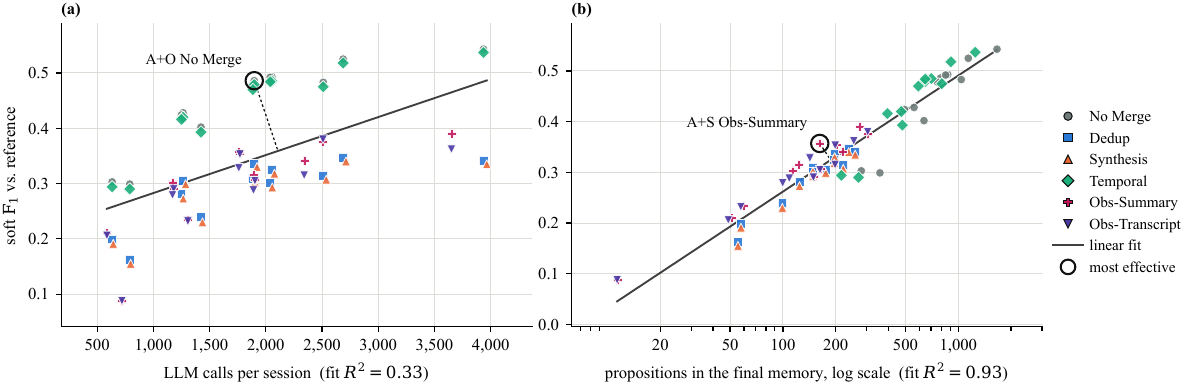}
        \caption{Soft $\mathrm{F}_1$ against cost for every modality subset $\times$ merging method (72 configurations, Table~\ref{tab:merging_soft_f1_split}): (a)~LLM calls per session, (b)~propositions in the final memory (log scale). The line is a least-squares fit through all points; the ringed point lies farthest above it. A: \textsc{AX}, M: \textsc{Metadata}, O: \textsc{OCR}, S: \textsc{Screen}.}
    \label{fig:pareto_cost}
\end{figure*}

\textbf{Where the cost goes.}
A session yields on average 289 \textsc{AX}, 359 \textsc{Metadata}, 558 \textsc{OCR} and 559 \textsc{Screen} observations, each costing two extraction calls (transcription, summary) plus one proposing call per five observations; a single modality therefore costs 630--1\,260 LLM calls and the full stack 3\,951, with calls adding across modalities (Fig.~\ref{fig:pareto_cost}a). Extraction is about 90\% of that in every configuration, proposing 10\%, merging at most 1\%. Proposition-level merging therefore cannot reduce compute, only the size of the memory. Observation-level merging is the only arm that removes calls, because it shrinks the stream before proposing, but the saving is bounded by the proposing share: it retains about 27\% of the propositions, so it removes roughly three quarters of the proposing calls, or 6--7\% of the total. The two cost axes of Figure~\ref{fig:pareto_cost} are thus nearly independent: panel~(a) is governed by how much is captured, panel~(b) by how much is kept.

\textbf{Two frontiers, two winners.}
On the call axis (Fig.~\ref{fig:pareto_cost}a) the configurations farthest above the trend are all unmerged pairs of one visual and one event-driven modality: \textsc{AX}+\textsc{OCR} (1\,897 calls, 0.486), \textsc{Metadata}+\textsc{OCR} (2\,054, 0.493) and \textsc{Metadata}+\textsc{Screen} (2\,040, 0.492). A single visual modality already captures most of the attainable quality; adding an event-driven modality buys 13--16\% more soft $\mathrm{F}_1$ for about 50\% more calls, and the full stack reaches 0.543 at twice the cost of a pair. On the memory-size axis (Fig.~\ref{fig:pareto_cost}b) quality is almost a function of size; the point farthest above the trend is \textsc{AX}+\textsc{Screen} with \emph{Obs-Summary}, 0.357 in 162 propositions. Below roughly 300 propositions the configurations above the trend are observation-level, above it \emph{Temporal} and \emph{No Merge}; \emph{Dedup} and \emph{Synthesis} sit on or below the trend on both axes.

\textbf{Modality contribution.}
\textsc{OCR} (0.428) and \textsc{Screen} (0.424) are the strongest single modalities and interchangeable, although \textsc{Screen} requires a vision-language model: the two carry the same content.\footnote{Their reference-memory centroids are 0.007 apart in cosine distance, against 0.08--0.13 for every other modality pair (Section~\ref{sec:data:modalities}). \textsc{Metadata} is the most distinct source by that measure yet the weakest alone, so its content is complementary rather than central.} \textsc{AX} (0.303) and \textsc{Metadata} (0.299) reach about 70\% of that quality at half the calls and at no acquisition cost, and they pay off as complements rather than substitutes: either one lifts \textsc{OCR} or \textsc{Screen} to 0.48--0.49, whereas \textsc{AX}+\textsc{Metadata} together reach only 0.402. Adding both to \textsc{OCR} gives 0.525, and all four modalities 0.543.

\textbf{Merging methods.}
At the proposition level only \emph{Temporal} merges almost for free: $-2$\% soft $\mathrm{F}_1$ for $-21$\% propositions and no extra calls. The rerank-based arms remove 78\% of propositions but lose 35--37\% of quality, and rewriting clusters with an LLM (\emph{Synthesis}) is never better than keeping the medoid (\emph{Dedup}) while adding the only merging calls in the study. Observation-level merging reaches the same compression ($-81$\%) with a slightly smaller loss ($-33$\%) and also removes proposing calls. Passing transcriptions to the proposer does not help once observations are selected (\emph{Obs-Transcript} 0.285 vs.\ \emph{Obs-Summary} 0.297), and \textsc{Metadata} alone collapses under observation-level merging (0.087): its summaries are so uniform that windowed de-duplication removes the evidence itself.

\textbf{Best trade-off.}
Capture one visual modality and one event-driven modality: \textsc{AX}+\textsc{OCR} is the most call-efficient configuration, and any pairing of \textsc{OCR} or \textsc{Screen} with \textsc{AX} or \textsc{Metadata} delivers 0.48--0.49 soft $\mathrm{F}_1$ at about half the calls of the full stack. On top of such a pair, \emph{Temporal} is the default we recommend: it costs no further calls and shrinks the memory by 21\% while keeping 98\% of its quality. When memory size is the binding constraint, merge at the observation level instead: \textsc{AX}+\textsc{Screen} with \emph{Obs-Summary} holds 0.357 in 162 propositions, and all four modalities 0.390 in 271, about a fifth of the unmerged memory, while also saving three quarters of the proposing calls.

\textbf{Can small models match frontier memory extraction?} \label{sec:resutls:visual}
Measured against the GPT-5.5 reference, the stronger local models are precise but incomplete. With all modalities the 4--9B Qwen and Granite models reach soft precision of 0.76--0.86, so precision does not separate them and the informative measure is how many of the frontier model's facts they recover. Only four of the twelve models recall at least half of the reference content even with every modality available, and the median model recalls 0.46.\footnote{Qwen3-VL-4B (0.54), Qwen3.5-4B (0.51), Gemma-4-E4B and Qwen3-VL-8B (0.50 each); the best overall memory is Qwen3-VL-4B at 0.645 soft $\mathrm{F}_1$. Qwen3-4B matches or beats Qwen3-8B and Qwen3.5-9B on every subset, while the 1.6B LFM2.5-VL falls to 0.370 with precision 0.35 and the 8B-A1B mixture with roughly 1B active parameters to 0.279.} Parameter count matters little above about 4B and a lot below it, and closing the recall gap comes from input coverage rather than scale: moving a 4B model from one modality to all adds about 0.17 soft $\mathrm{F}_1$ and roughly doubles recall, while doubling its size adds nothing. Small on-device models can thus build a trustworthy memory, but not yet a complete one.


\begin{figure}[t]
  \centering
  {\tiny
   \makebox[0.51\textwidth][l]{\textbf{(a)}}\hfill
   \makebox[0.47\textwidth][l]{\textbf{(b)}}}\\[1pt]
   \begin{minipage}[t]{0.51\textwidth}
    \vspace{0pt}
    \includegraphics[width=\linewidth]{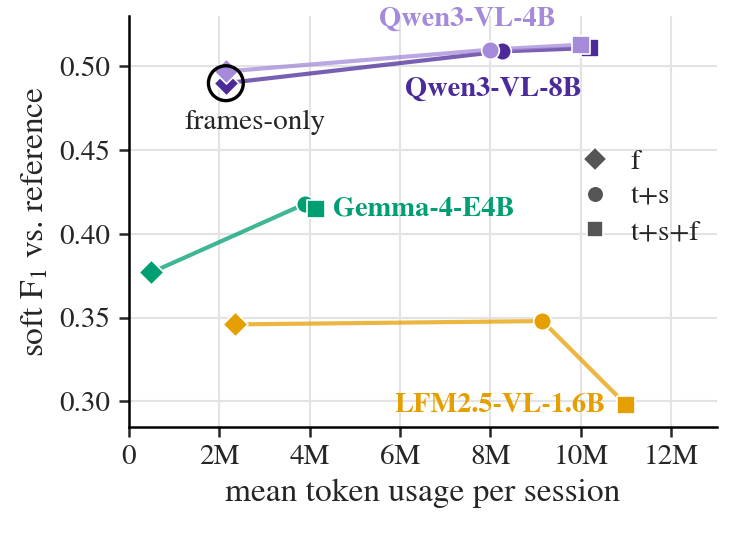}
  \end{minipage}\hfill
  \begin{minipage}[t]{0.47\textwidth}
    \vspace{8pt}
    \scriptsize
    \setlength{\tabcolsep}{2pt}
    \renewcommand{\arraystretch}{0.88}
    \begin{tabular}{@{}lrrrr@{}}
      \toprule
      Model & \textbf{t+s} & \textbf{f} & \textbf{t+s+f} & t+s/f \\
      \midrule
      Qwen3-VL-8B              & 76.0k & 20.1k & 94.7k  & 3.8$\times$ \\
      \quad\textit{per hour}   & 3.41M & 0.90M & 4.25M  &             \\
      Qwen3-VL-4B              & 75.4k & 20.1k & 93.7k  & 3.8$\times$ \\
      \quad\textit{per hour}   & 3.39M & 0.90M & 4.21M  &             \\
      Gemma-4-E4B              & 34.8k &  4.2k & 37.5k  & 8.3$\times$ \\
      \quad\textit{per hour}   & 1.56M & 0.19M & 1.68M  &             \\
      LFM2.5-VL-1.6B           & 81.8k & 20.4k & 104.7k & 4.0$\times$ \\
      \quad\textit{per hour}   & 3.67M & 0.92M & 4.70M  &             \\
      \midrule
      LLM calls                & 11    & 1     & 11     &             \\
      \quad\textit{per hour}   & 494   & 45    & 494    &             \\
      \bottomrule
    \end{tabular}
  \end{minipage}
  \vspace{-2pt}
  \caption{Soft $F_1$ of \textsc{Screen} propositions by input to the proposition step, mean over 12 sessions: (a) against token usage per session; (b) tokens and LLM calls per batch of five frame pairs and per hour of screen activity (${\sim}$45 batches, i.e.\ ${\sim}$225 frame pairs; range 143--318 across sessions).}
  \label{fig:ablation}
\end{figure}

\textbf{Does \textsc{Screen} need the observation step?} We compare three inputs to the proposition step, holding frames, batches, prompts and generation settings fixed: \textbf{t+s}, transcription and summary text only (the GUM-style observation pipeline used throughout this paper); \textbf{f}, the frames given directly to the VLM; and \textbf{t+s+f}, both. Fig.~\ref{fig:ablation} (a) reports soft $F_1$ on 12 sessions. Proposing directly from frames comes within $0.019$, $0.013$ and $0.002$ of \textbf{t+s} for Qwen3-VL-8B, Qwen3-VL-4B and LFM2.5-VL-1.6B, and adding frames on top of the observations (\textbf{t+s+f}) never helps beyond run-to-run variation. Frames-only is also far cheaper: \textbf{t+s} makes $2k{+}1$ LLM calls per batch of $k$ frame pairs where \textbf{f} makes one, cutting token usage by $3.8$--$8.3\times$ across the four models (see Fig.~\ref{fig:ablation} (b)). Since the reference itself was built through observations, information that exists only in the pixels could not be rewarded in any arm. To bound it, we generated frames-only propositions with GPT-5.5 on the same batches: 93\% of them are already in the four-modality reference (soft precision 0.93, range 0.85--0.99 across sessions), and their centroid lies within 0.003 of the observation-based \textsc{Screen} centroid. For a strong VLM, almost everything it reads from the pixels survives the observation step. The unmatched share grows as a session's screen content becomes more visual than textual; whether these are losses of the observation step or unsupported inferences is left for future work.

\textbf{Limitations.}
Quality is measured as agreement with a single frontier model, not with ground truth about the user, so facts the reference misses or invents are invisible to our metrics. The 13 sessions are knowledge work on macOS by 12 users, and the modality costs reflect our recording tool. And all merging thresholds were fixed to one setting. The soft metrics rely on sentence embeddings and a calibrated similarity band, which may credit paraphrases unevenly across modalities.

\textbf{Future work.}
The clearest direction is to move redundancy removal earlier still: nine out of ten calls are spent before the first proposition exists, so only de-duplicating raw observations before any model sees them, on model-free signals such as window identity, text hashes or frame differences, can make the pipeline substantially cheaper, and our observation-level results suggest that removing redundant evidence early costs less quality than removing redundant conclusions late. A second direction is adaptive capture, recording the expensive visual channel only when the cheap channels signal novelty, since the recall gap is closed by coverage. Finally, the observation-level merge should be given a time-bounded second pass, and evaluation should move from a frontier reference to user-validated facts.



\begin{credits}

\subsubsection{\discintname}

The authors have no competing interests to declare that are
relevant to the content of this article.
\end{credits}

\bibliographystyle{splncs04}
\bibliography{bibliography}

\appendix

\end{document}